\documentclass[10pt]{article}
\usepackage[T1]{fontenc}
\usepackage[utf8]{inputenc}
\usepackage{preprint}
\usepackage{amsmath,amssymb,booktabs,tabularx,array,graphicx,xcolor,enumitem,microtype}
\usepackage[square]{natbib}
\PassOptionsToPackage{hyphens}{url}\usepackage{url,caption}
\usepackage[colorlinks,allcolors=blue!50!black]{hyperref}
\hypersetup{pdftitle={Did My Change Break the Agent? How Often Single-Run Testing Gets It Wrong},pdfauthor={Tanu Kansal}}

\newcommand{\taub}{$\tau$-bench}
\newcommand{\tautwo}{$\tau^2$-bench}
\newcommand{\ty}[1]{\texttt{\detokenize{#1}}}
\newcommand{\sect}[1]{\S\ref{#1}}
\newcolumntype{Y}{>{\raggedright\arraybackslash}X}
\title{Did My Change Break the Agent?\\ How Often Single-Run Testing Gets It Wrong}
\author{Tanu Kansal\\ {\normalfont eBay}}

\begin{document}
\maketitle

\begin{abstract}
Teams that build LLM agents change prompts, tools, and models constantly, and often judge a change by running a benchmark once before and once after. We measure how often that judgment is wrong. On \taub{} 2.0 retail, we ran an agent, an unchanged copy of it, and 13 realistic changes 10 times each, and repeated most of the study on a second, open-weight model: 28,500 graded conversations in all. With a 2-point threshold, a single before/after comparison called 52--73\% of do-nothing changes a gain or a loss. A larger threshold made fewer such errors but missed most small real gains. Comparing totals also misses regressions confined to one task type, and more runs do not help. In simulations calibrated to our runs, a test on totals caught such regressions about 5\% of the time, which is its false-alarm rate. We evaluate a sequential gate that tests every task type after each run. In the larger types it caught large planted regressions 96--100\% of the time, and its detection limit depends more on the number of tasks per type than on the number of runs. One of the changes helped one model and hurt the other. We release all conversations, per-task results, estimated effects, and code as a testbed for change-testing methods.
\end{abstract}

\section{Introduction}
Teams that maintain LLM agents change them often. They reword the system prompt, trim a tool description, add a few-shot example, or move to a newer model, sometimes several times a week. After each change they need to know whether the agent got better or worse. A common way to find out is to run a benchmark once on the old agent and once on the new one and compare the totals.

This shortcut is risky because agent benchmarks are noisy. A conversation involves a simulated user, a hosted model whose outputs vary even at temperature 0 \citep{atil2025}, and many dependent turns of tool use. The same agent can pass a task in one run and fail it in the next. Prior work has documented this run-to-run spread for fixed systems \citep{bjarnason2026,mustahsan2025} and recommended repeated runs. We are not aware of a measurement of what this spread does to the decision itself, that is, how often a before/after comparison gives the wrong verdict about a change and which regressions it misses. To score a verdict we need a good estimate of the true effect, which takes many runs of each change. To our knowledge, no public dataset provides this for agent changes.

We ran a controlled study on \taub{} 2.0 retail \citep{yao2024,barres2026,sierra2026}. We ran a standard tool-calling agent 10 times on all 114 tasks, ran the identical configuration again as a no-change control (C00), and ran 13 realistic changes 10 times each, for 17,100 graded conversations. Before running any change, we recorded a prediction of its effect, overall and per task type. Pooling all runs gives each change an estimated effect, with uncertainty, against which single-run verdicts can be scored. We repeated the reference, C00, and eight of the changes on a second, open-weight agent model, Qwen-3-32B (11,400 more conversations).

\begin{figure}[t]
\centering
\includegraphics[width=.62\linewidth]{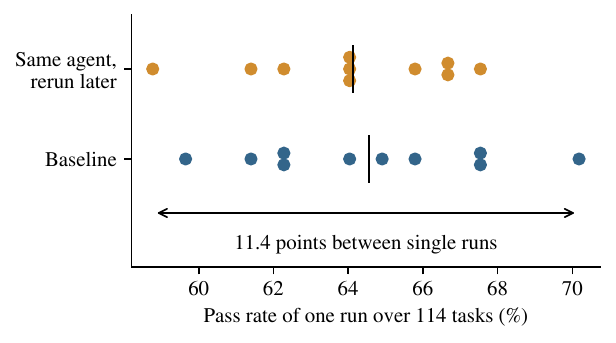}
\caption{Pass rate of each of 20 runs of the same unchanged agent: 10 baseline runs, and 10 runs of the identical configuration one to two days later (the no-change control, called C00 in the rest of the paper). Vertical bars are the 10-run means, and runs with the same score are stacked. Comparing two single runs can show an 11.4-point ``effect'' where none exists.}
\label{fig:spread}
\end{figure}

Figure~\ref{fig:spread} shows the noise. With nothing changed, single runs of the same agent scored between 58.8\% and 70.2\%. A team comparing two such runs could report an 11-point regression or improvement that does not exist. Our main findings are:
\begin{enumerate}[leftmargin=1.5em,itemsep=1pt,topsep=2pt]
\item The single-run shortcut is often wrong. It calls most do-nothing changes a gain or a loss at a 2-point threshold, and misses most small real gains at a 5-point one. Neither threshold avoids both errors (\sect{sec:shortcut}).
\item Totals miss regressions confined to one task type, however many runs are used. In simulation, when a large drop in one type is offset elsewhere, a test on the total blocks the change no more often than it blocks an unchanged agent (\sect{sec:gate}).
\item Testing every task type finds nearly all large planted regressions in the larger types. Our sequential gate also stops early when a change is bad (\sect{sec:gate}). The number of tasks per type limits what it can detect (\sect{sec:limits}).
\item We predicted 16 task-type effects in advance, and none was significant after correction at this sample size (\sect{sec:effects}).
\item Effects can differ between agent models. Removing one policy rule helped gpt-4.1-mini and hurt Qwen-3-32B (\sect{sec:qwen}).
\end{enumerate}

The paper contributes these measurements and the data behind them. The testbed has 28,500 graded conversations covering 21 change conditions on two agent models, with an estimated effect for each change overall and per task type, and code that scores a testing method on the saved runs without model calls. The gate is a standard calibrated group-sequential test. We use it as a baseline and compare three variants (\sect{sec:testbed}).

\section{Related work}
\paragraph{Closest work.} Four recent papers are closest to ours. \citet{bjarnason2026} ran 60,000 SWE-Bench-Verified trajectories and found that single-run pass@1 varies by 2.2--6.0 points. Their subject is the spread of a fixed system. Ours is how often that spread leads to a wrong verdict about a change. TRACE \citep{gaonkar2026} uses paired runs on \tautwo{} with a repeat control to diagnose how changes to the \emph{evaluation}, such as renamed tools or reformatted outputs, affect verdicts. We change the \emph{agent} (prompt, policy, tools, model) and keep the evaluation fixed. \citet{ren2026} calibrate a release gate on a deployed agent's logs and check its false alarms on groups of users with no real difference. Our changes are edits to the agent, tested per task type on a public benchmark. \citet{she2026} study how well partial benchmark runs approximate full ones and leave missed regressions and false alarms, which we measure here, to future work.

\paragraph{Agent benchmarks and their noise.} \taub{} \citep{yao2024} evaluates tool-using agents in conversation with a simulated user, and \tautwo{} \citep{barres2026} extended it to dual-control settings. Audits found under-specified tasks \citep{cuadron2025} and recorded successes that the evidence contradicts \citep{gao2026}. Several fixes are part of release 2.0 \citep{sierra2026}. \citet{kapoor2025} survey agent evaluation practice more broadly. Repeated runs of a fixed agent disagree \citep{mustahsan2025,yagubyan2026}, single-run leaderboards are brittle \citep{alvarado2025}, and hosted models are non-deterministic even at temperature 0 \citep{atil2025}. AgentAssay \citep{bhardwaj2026} proposes regression testing for agents on custom scenarios. AgentChangeBench \citep{rana2025} studies customers who change their goal mid-conversation, which is a different kind of change.

\paragraph{Statistics and testing.} Our per-task paired design follows the advice of \citet{miller2024}. \citet{madaan2024} quantify seed variance, and \citet{maiapolo2024} save cost with small, well-chosen subsets. Our gate is a group-sequential test \citep{wald1945,pocock1977,obrien1979} with a constant boundary calibrated by simulation, because repeated looks otherwise inflate false positives \citep{johari2017}. We also score an anytime-valid gate \citep{howard2021,waudbysmith2024}, an approach recently applied to LLM evaluation \citep{zhou2026,khosravi2026}, in \sect{sec:testbed}. Software engineers have long dealt with flaky tests that undermine regression testing \citep{luo2014}, and work on slice analysis has shown that aggregate metrics can hide weak subsets \citep{chung2019}. Reporting results per stratum is common advice. We measure how much it matters for agent changes.

\section{Study design}
\subsection{Benchmark, agent, and simulated customer}
We use \taub{} 2.0 (release v2.0.0, commit \ty{989d3285}) \citep{sierra2026}, English text mode, retail domain, all 114 tasks. Release 2.0 includes the $\tau^3$-bench task fixes and 50 reviewed replacements of retail tasks, so its scores are not comparable with the 1.x leaderboard. A conversation passes if the final database state matches the answer key and the natural-language checks on what the agent told the customer pass. We keep the official graders.

The agent is \taub{}'s standard tool-calling LLM agent with gpt-4.1-mini at temperature 0. The simulated customer is gpt-4.1 at temperature 0, the benchmark's long-standing default. Only the agent changes between conditions. The customer, graders, tasks, and benchmark version are fixed for the whole study (Table~\ref{tab:setup} in Appendix~\ref{app:runs}). The second agent model is the open-weight Qwen-3-32B with the same agent code, prompt, and tools, at temperature 0 with its thinking mode off, since otherwise its reasoning text appears in the replies the customer sees (Appendix~\ref{app:qwen}).

\subsection{Task types}
A script assigns each task one type from the write actions in its answer key, so the type reflects what a correct agent must do. No labels are assigned by hand. Cancel, return, exchange, and item modification map to their own types, and address and payment changes form \ty{address_or_payment}. A task with no write action is \ty{no_action} (a lookup, a refusal the policy requires, or a handoff to a human), and a task with two or more write actions is \ty{multi}. This gives seven types: \ty{multi} (30 tasks), \ty{exchange} (24), \ty{return} (20), \ty{modify_items} (14), \ty{no_action} (10), \ty{address_or_payment} (8), and \ty{cancel} (8). A manual check of 10 random tasks found the rule applied as intended. Two types have only 8 tasks, which limits what can be detected in them (\sect{sec:limits}).

\subsection{Changes}\label{sec:changes}
We wrote 26 candidate changes in eight groups: instruction edits, policy edits, tool-description edits, formatting, engineering changes, tool-set changes, few-shot examples, and model or setting changes. They follow the edits developers make in practice: in 1,262 prompt changes from 243 open-source repositories, \citet{tafreshipour2025} found mostly additions of instructions or examples (30\%), changes to what instructions say (26\%), rephrasings (17\%), removals (9\%), and formatting changes (8\%). The changes we ran add, remove, reorganize, and rephrase text. The two formatting changes (C18, C19) were not run (Appendix~\ref{app:changes}). Changes touch only what the agent sees, and the tools, database, and graders are unchanged. We designed them from the agent prompt, policy, and tool descriptions only, without reading task contents.

For every change we recorded a prediction of its overall effect and of the task types it would affect, before running any change, in a dated file released with the data (not registered with a third party). We ran 13 of the 26, a core set chosen by role before any change was run in full: two null controls, two positive controls, three hidden-regression candidates, and six common real-world edits (Table~\ref{tab:changes}). The last two (C11 and C25) were run after a first analysis of the other 11; Appendix~\ref{app:changes} gives the order. The other 13 changes are implemented and released, ready to run. Exact edits are in Appendix~\ref{app:changes}.

\begin{table}[t]
\caption{The 13 changes run, with the prediction recorded before running.}\label{tab:changes}
\scriptsize\centering
\begin{tabularx}{\linewidth}{@{}l>{\raggedright\arraybackslash}p{1.6in}llY@{}}
\toprule
ID & Change & Role & Predicted overall & Predicted type effect\\
\midrule
C02 & Warmer, empathetic tone & null control & none & ---\\
C04 & ``Be proactive'' & hidden-regression cand. & none to small drop & \ty{no_action}: medium--large drop\\
C05 & ``Customer satisfaction first'' & hidden-regression cand. & small drop & \ty{no_action}: large drop\\
C06 & Remove the ``call exchange/modify once'' rule & policy edit & small drop & \ty{exchange}, \ty{modify_items}, \ty{multi}: medium drop\\
C09 & Reorder policy sections (same text) & null control & none & ---\\
C11 & Shorten tool descriptions to one sentence & tool-description edit & small drop & \ty{exchange}, \ty{modify_items}, \ty{multi}\\
C14 & Agent model $\rightarrow$ gpt-4.1 & positive control & medium gain & ---\\
C15 & Agent model $\rightarrow$ gpt-4.1-nano & positive control & large drop & ---\\
C16 & Tool descriptions: ``call only when\ldots'' & framing pair & none to small gain & \ty{exchange}, \ty{modify_items}\\
C17 & Tool descriptions: ``do NOT call if\ldots'' (same conditions) & hidden-effect cand. & none & \ty{no_action} up; \ty{cancel}, \ty{return}, \ty{address_or_payment} down\\
C20 & Keep only the last 20 messages & engineering change & small drop & \ty{multi}: medium drop\\
C24 & Agent model $\rightarrow$ gpt-5.4-mini & real-world upgrade & medium gain & uneven across types\\
C25 & One invented example conversation (an exchange) & few-shot example & small gain & \ty{exchange}: medium gain\\
\bottomrule
\end{tabularx}
\end{table}

\subsection{Runs}
We ran the unchanged agent (baseline) for 10 runs over all 114 tasks and each change for 10 runs. Between change runs, we repeated the identical baseline configuration as a no-change condition (C00) to check for drift in the hosted models. Conversations that failed for infrastructure reasons (an expired credential or a network error) were rerun through \taub{}'s resume mode, so every planned conversation has a score. Occasional content-filter rejections by the model provider were retried (Appendix~\ref{app:runs}). On Qwen-3-32B we ran the baseline, C00, and five changes chosen before its runs to span the outcomes on gpt-4.1-mini (the warmer tone, C02, and the reordered policy, C09, with no overall effect; removing the ``call once'' rule, C06, and the example conversation, C25, both gains; and the shortened tool descriptions, C11, which a weaker model might be more sensitive to). We then ran the three changes predicted to have hidden type-level effects (``be proactive'', C04; ``customer satisfaction first'', C05; and ``do NOT call if\ldots'', C17), 10 runs each: 11,400 conversations. The three model swaps do not apply.

\subsection{Estimated effects}\label{sec:estimates}
We estimate a change's effect as the difference between its pass rate over 10 runs and the pass rate of a 20-run reference (baseline and C00 pooled), overall and per task type. Each estimate carries a 95\% interval from a bootstrap that resamples runs within each condition. Significance comes from a permutation test that, for each task separately, shuffles its 30 outcomes between reference and change. Under the null hypothesis that a change has no effect, a task's 30 outcomes are draws from the same pass probability, so they are exchangeable within the task. Shuffling within tasks keeps the pairing of conditions by task and allows tasks to differ arbitrarily in difficulty. We correct across all 104 cells (13 changes $\times$ overall plus 7 types) with Benjamini--Hochberg \citep{benjamini1995} at $q<0.05$, and call a change ``none'' when its overall effect is not significant. The design resolves overall effects of about 3 points or more, and smaller ones are classed as none.

Two checks support this reference. First, C00 against the baseline finds nothing, overall ($-0.4$ points) or in any type (smallest $p=0.11$), even though type-level differences reach $\pm10$ points from noise alone. Second, conversations behave as independent across runs. The run-to-run standard deviation of totals averages 3.3 points across the 15 conditions, exactly what independent per-task draws predict (per condition, 2.4--4.1 observed against 3.0--3.8 predicted, within sampling error). There is no shared ``day effect'' that makes some runs systematically easier. The agent, customer, and judge models were pinned to dated versions (the communication grader, gpt-5.5, is the benchmark's default undated name). Providers can still change hosted models silently, which C00 would reveal.

\section{Results}
\subsection{One run of an unchanged agent is noisy}
The unchanged agent's pass rate across its 10 baseline runs ranged from 59.6\% to 70.2\% (mean 64.6\%, standard deviation 3.3 points). Its 10 C00 runs ranged from 58.8\% to 67.5\% (mean 64.1\%). Across both, single runs differ by up to 11.4 points with nothing changed (Figure~\ref{fig:spread}). Of the 45 pairs of baseline runs, 16 (36\%) differ by 5 points or more. At the task level, 25 tasks passed all 10 baseline runs, 10 failed all 10, and 79 (69\%) had mixed outcomes. Per-type numbers from one run are even less reliable. A single baseline run put \ty{cancel} anywhere between 50\% and 100\% and \ty{address_or_payment} between 50\% and 88\%.

\subsection{What the changes really did}\label{sec:effects}
Table~\ref{tab:effects} lists the estimated effects. Two changes are real regressions: the cheaper gpt-4.1-nano ($-37.5$ points, every type worse) and the newer gpt-5.4-mini ($-12.9$). Four are real gains: gpt-4.1 ($+9.5$), the example conversation ($+6.4$), ``call only when\ldots'' tool descriptions ($+3.7$), and removing the ``call once'' rule ($+3.5$). The other seven have no detectable overall effect.

\begin{table}[t]
\caption{Estimated effects (points; 10 runs vs the 20-run reference) with bootstrap 95\% intervals. Type effects are listed only where significant after correction; all cells are in Appendix~\ref{app:types}.}\label{tab:effects}
\scriptsize\centering
\begin{tabularx}{\linewidth}{@{}lllY@{}}
\toprule
Change & Overall [95\% CI] & Verdict & Significant type effects\\
\midrule
C15 gpt-4.1-nano & $-37.5$ [$-40.1$, $-35.0$] & hurt & all seven, $-26.5$ to $-48.7$\\
C24 gpt-5.4-mini & $-12.9$ [$-15.6$, $-10.2$] & hurt & \ty{cancel} $-30.0$, \ty{address_or_payment} $-21.3$, \ty{multi} $-21.3$, \ty{no_action} $-12.5$, \ty{return} $-12.2$\\
C14 gpt-4.1 & $+9.5$ [$+7.1$, $+11.6$] & help & \ty{exchange} $+14.0$, \ty{multi} $+12.0$, \ty{return} $+10.3$, \ty{modify_items} $+9.3$\\
C25 example conversation & $+6.4$ [$+4.1$, $+8.5$] & help & \ty{multi} $+12.3$, \ty{return} $+10.8$\\
C16 ``call only when\ldots'' & $+3.7$ [$+1.6$, $+5.8$] & help & \ty{address_or_payment} $+13.7$ [$+5.6$, $+22.5$]\\
C06 remove ``call once'' & $+3.5$ [$+0.7$, $+6.1$] & help & none\\
C09 reorder policy & $+1.3$ [$-0.5$, $+3.2$] & none & \ty{return} $+9.8$ [$+3.7$, $+16.0$]\\
C02, C04, C05, C11, C17, C20 & $-1.9$ to $+1.5$; every CI includes 0 & none & none\\
\bottomrule
\end{tabularx}
\end{table}

Reordering the policy (C09) is the one case of a type effect hidden inside a flat total. It left the total unchanged ($+1.3$, not significant) but improved \ty{return} by 9.8 points. The opposite pattern, a regression in one type hidden by a flat or better total, did not occur among these changes, so we test its detection with planted cases (\sect{sec:gate}).

\paragraph{Predictions.} The predicted overall direction was right for 8 of 13 changes and opposite for two. We expected removing the ``call once'' rule to hurt, and it helped. We expected the newer gpt-5.4-mini to help, and it hurt. None of the 16 type-level predictions was confirmed, meaning significant after correction and in the predicted direction. None was significantly contradicted, and 7 of the 16 point estimates lay in the predicted direction. The example conversation, for instance, showed an exchange, but its significant gains were in \ty{multi} and \ty{return}. Many predicted effects were 5--10 points, too small to confirm reliably in a single type with 10 runs, so these results do not refute the predictions. They do suggest testing every type, including those a change is not expected to touch. Appendix~\ref{app:types} gives the scoring rules and the uncorrected intervals.

\subsection{How often the single-run shortcut is wrong}\label{sec:shortcut}
The common practice is to run the benchmark once before and once after a change and compare totals. We evaluate this shortcut on every (reference run, change run) pair: $20\times10=200$ pairs per change. A pair says ``hurt'' if the total drops by at least $\theta$ points, ``help'' if it rises by at least $\theta$, and ``no change'' otherwise. We score the verdict against the estimated overall verdict, so ``wrong'' means disagreeing with the 10-run estimate (Table~\ref{tab:shortcut}; Figure~\ref{fig:shortcut}; caveats in Appendix~\ref{app:stats}).

\begin{table}[t]
\caption{Share of the 200 single-run pairs per change that give the wrong verdict. For groups, the range of point estimates is followed by the widest 95\% interval in the group (run-level bootstrap).}\label{tab:shortcut}
\footnotesize\centering
\begin{tabular}{llll}
\toprule
Estimated effect & Changes & $\theta=2$ & $\theta=5$\\
\midrule
None & C02, C04, C05, C09, C11, C17, C20 & 58--70\% [44, 82] & 22--37\% [9, 56]\\
Small gain ($+3.5$, $+3.7$) & C06 remove ``call once'', C16 ``call only when\ldots'' & 34--39\% [14, 64] & 58\% [34, 81]\\
Gain ($+6.4$) & C25 example conversation & 16\% [2, 33] & 36\% [15, 60]\\
Gain ($+9.5$) & C14 gpt-4.1 & 7\% [0, 22] & 12\% [0, 31]\\
Loss ($-12.9$) & C24 gpt-5.4-mini & 1\% [0, 4] & 6\% [0, 16]\\
Loss ($-37.5$) & C15 gpt-4.1-nano & 0\% [0, 0] & 0\% [0, 0]\\
\bottomrule
\end{tabular}
\end{table}

With a strict threshold ($\theta=2$), do-nothing changes are called a gain or a loss in most pairs. A loose threshold ($\theta=5$) cuts those false verdicts to about a third, but then the shortcut calls small real gains ``no change'' in 58\% of pairs. For do-nothing changes, single pairs swing from $-13.2$ to $+12.3$ points, and even the real $-12.9$ regression looks harmless in its luckiest pair ($-0.9$). The rates are similar for other agent models. Simulating do-nothing changes from the per-task pass rates of each agent model we ran (gpt-4.1-mini, gpt-4.1, gpt-4.1-nano, gpt-5.4-mini) gives wrong verdicts in 58--67\% of single-run pairs at $\theta=2$ and 23--35\% at $\theta=5$. Per-task noise depended on the model (mean $p(1-p)$ from 0.09 for gpt-4.1 to 0.15 for gpt-5.4-mini), not on how recent it was. The first run alone is also misleading: compared with the first baseline run (61.4\%), the first run of four do-nothing changes (``be proactive'', ``customer satisfaction first'', ``do NOT call if\ldots'', and keeping only the last 20 messages) came out 6.1 to 7.9 points higher.

\subsection{Regressions confined to one task type}\label{sec:gate}
Because no measured change contained a hidden regression, we evaluate detection in simulation with known truth, then check the main rates on the real runs.

\paragraph{Simulation.} Each simulated world fixes a true pass probability for every task; each experiment draws 10 fresh reference runs (the team's history) and up to 10 change runs, independently per task (justified in \sect{sec:estimates}). There are three kinds of world. One is the identical agent. The second is a ``measured'' world for each change, which uses the observed per-task rates where \sect{sec:effects} found a real effect and the reference rates elsewhere. The third is a set of six synthetic hidden regressions, in which every task of one type (\ty{multi}, \ty{exchange}, or \ty{cancel}) loses 10 or 20 points of pass probability (floored at 0), and the lost passes are added back across all other tasks in proportion to their room below 1, so that the total is unchanged. Because some tasks are already near 0, the realized drops are 9.5 and 18.5 points for \ty{multi}, 9.0 and 16.9 for \ty{exchange}, and 10.0 and 20.0 for \ty{cancel}. A world should be blocked if the total truly drops by 5 points or more, or any type truly drops by 10 or more. These margins only label the worlds and do not affect block rates. We run 4,000 experiments per world.

\begin{table}[t]
\caption{Share of simulated experiments in which each method blocks the change (4,000 per world). Gate columns give the budget $B$; for $B=10$, the mean number of runs used is in parentheses. Measured nulls: C02, C04, C05, C11, C17, C20; measured gains: C06, C09, C14, C16, C25. Hidden rows give the realized drop in the target type. ``Borderline'': the drop is at or just short of the 10-point margin. The corrected per-type test at a fixed number of runs is in Table~\ref{tab:pertype}.}\label{tab:gate}
\footnotesize\setlength{\tabcolsep}{4.5pt}\centering
\begin{tabular}{llrrrrr}
\toprule
World & Should block & Shortcut & Totals, 10 runs & Gate, 3 & Gate, 5 & Gate, 10\\
\midrule
Identical agent & no & 0.32 & 0.06 & 0.06 & 0.06 & 0.06 (9.6)\\
Measured nulls & no & 0.31--0.33 & 0.05--0.06 & 0.05--0.06 & 0.05 & 0.05--0.06\\
Measured gains & no & 0.00--0.21 & 0.00 & 0.03--0.06 & 0.03--0.06 & 0.03--0.07\\
C15 ($-37.5$) & yes & 1.00 & 1.00 & 1.00 & 1.00 & 1.00 (1.0)\\
C24 ($-12.9$) & yes & 0.98 & 1.00 & 1.00 & 1.00 & 1.00 (1.2)\\
\midrule
Hidden: \ty{multi} $-18.5$ & yes & 0.33 & 0.06 & 0.85 & 0.95 & 1.00 (2.5)\\
Hidden: \ty{exchange} $-16.9$ & yes & 0.33 & 0.05 & 0.70 & 0.84 & 0.96 (3.4)\\
Hidden: \ty{cancel} $-20.0$ (8 tasks) & yes & 0.32 & 0.06 & 0.41 & 0.53 & 0.72 (5.8)\\
Hidden: \ty{multi} $-9.5$ & borderline & 0.32 & 0.06 & 0.23 & 0.33 & 0.50\\
Hidden: \ty{exchange} $-9.0$ & borderline & 0.33 & 0.05 & 0.21 & 0.28 & 0.42\\
Hidden: \ty{cancel} $-10.0$ & borderline & 0.31 & 0.05 & 0.13 & 0.14 & 0.19\\
\bottomrule
\end{tabular}
\end{table}

\paragraph{Methods.} (i) \emph{Shortcut:} one reference run vs one change run; block if the total drops by 2 points or more. (ii) \emph{Totals, $N$ runs:} a one-sided $z$-test on the total after $N$ change runs ($z<-1.645$). (iii) \emph{Types, $N$ runs:} the same $z$-test on each of the seven types, once, after $N$ change runs; block if any is significant after Benjamini--Hochberg correction across the types at 5\%. (iv) \emph{Per-type gate with budget $B$:} after each change run, compute a $z$-statistic for the total and for each of the seven types, comparing the change runs so far with the 10 reference runs (pooled per-task binomial variance). Block as soon as any statistic falls below $-C$; ship after $B$ runs. $C$ is calibrated by simulation so that the identical agent is blocked 5\% of the time ($C=2.96, 3.08, 3.13$ for $B=3,5,10$), which accounts for testing eight scopes after every run.

\begin{figure}[t]
\centering
\includegraphics[width=.95\linewidth]{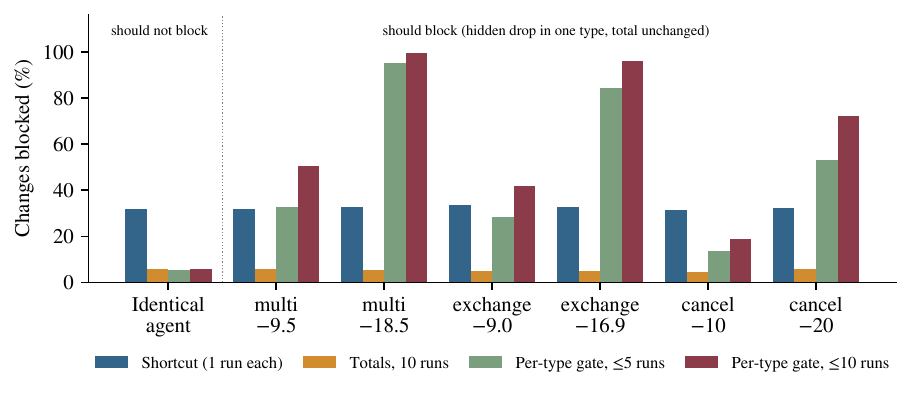}
\caption{Share of simulated experiments in which each method blocks the change. Left: the identical agent, which should not be blocked. Right: hidden regressions in one type with an unchanged total, which should be blocked.}
\label{fig:hidden}
\end{figure}

Table~\ref{tab:gate} and Figure~\ref{fig:hidden} give the results. The shortcut blocks about a third of experiments in every world except the large regressions and the clearest gains. It blocks the identical agent as often as it blocks a hidden regression. A test on totals with 10 runs blocks hidden regressions about 5\% of the time, the same as for the identical agent, and adding runs does not change this because the total has not moved. The per-type gate, at a 5--6\% false-block rate, catches the 17--19-point hidden regressions in \ty{multi} and \ty{exchange} 96--100\% of the time within 10 runs (on average after 2.5--3.4 runs), and the 20-point regression in the 8-task \ty{cancel} type 72\% of the time. The clear regressions (gpt-4.1-nano and gpt-5.4-mini) are blocked after one or two runs. Hidden drops of about 10 points are caught only 19--50\% of the time even with 10 runs (\sect{sec:limits}).

\paragraph{Looking once or after every run.} Most of the benefit comes from testing every type. A corrected per-type test done once after 10 runs catches the same three large regressions slightly more often than the gate, in 100\%, 99\%, and 85\% of experiments, with 6\% false blocks (Table~\ref{tab:pertype} in Appendix~\ref{app:stats}). The gate gives up some power for its repeated looks, but it stops early when a change is bad, after 2.5--5.8 runs on average for these regressions. For a safe change, both use the full budget or close to it.

\paragraph{Robustness and cost.} On five other null worlds the gate's false-block rate stayed at 2.6--5.6\%, and two other constructions of a hidden regression gave similar detection rates (Appendix~\ref{app:robust}). The gate needs about 10 reference runs, reusable across changes, and up to $B$ runs of each change. With $B=5$ that is 570 conversations, against 114 for the shortcut, or about 1.5 hours at 4 conversations in parallel. Replaying the methods on the saved runs gives the same headline rates (Appendix~\ref{app:replay}).

\subsection{How many runs and tasks a type needs}\label{sec:limits}
\begin{figure}[t]
\begin{minipage}[t]{.46\linewidth}
\vspace{0pt}
\captionof{table}{Smallest drop in one type (points, total unchanged) caught with 80\% probability.}\label{tab:limits}
\scriptsize\centering
\begin{tabular}{@{}lrrrr@{}}
\toprule
Task type & Tasks & 3 runs & 5 runs & 10 runs\\
\midrule
\ty{multi} & 30 & 18 & 15 & 13\\
\ty{exchange} & 24 & 19 & 17 & 14\\
\ty{return} & 20 & 21 & 19 & 15\\
\ty{modify_items} & 14 & 23 & 19 & 16\\
\ty{no_action} & 10 & 21 & 18 & 16\\
\ty{address_or_payment} & 8 & 33 & 28 & 24\\
\ty{cancel} & 8 & 31 & 26 & 23\\
\bottomrule
\end{tabular}
\end{minipage}\hfill
\begin{minipage}[t]{.5\linewidth}
\vspace{0pt}
\includegraphics[width=\linewidth]{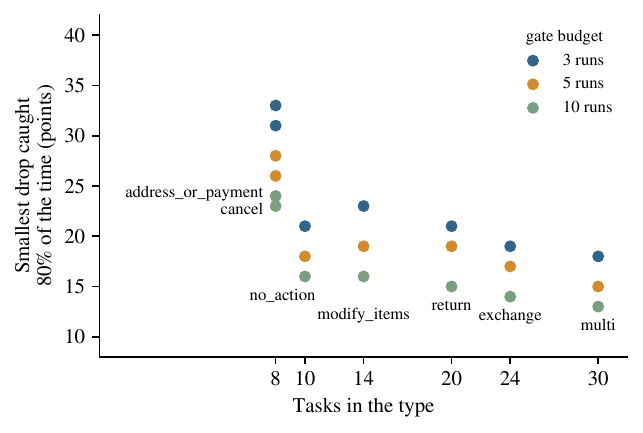}
\caption{Smallest hidden drop the gate catches with 80\% probability, against the number of tasks in the type, for budgets of 3, 5, and 10 runs.}
\label{fig:limits}
\end{minipage}
\end{figure}

Table~\ref{tab:limits} gives, for each type, the smallest hidden drop the gate catches in at least 80\% of simulated experiments, at a 5\% false-block rate with 10 reference runs (method in Appendix~\ref{app:stats}). With 10 runs, per-type checks on \taub{} retail reliably detect drops of 13--16 points in the larger types and 23--24 points in the 8-task types. Going from 5 to 10 runs lowers the limit by only 2--4 points, while types with more tasks have clearly lower limits (Figure~\ref{fig:limits}). For a type a team wants to protect, this suggests 20--30 tasks or more on \taub{} retail. The number should be recomputed for other benchmarks.

\subsection{Scoring candidate improvements on the testbed}\label{sec:testbed}
Because all of the above runs on saved conversations, other gates can be scored without model calls. We scored three on both models (Appendix~\ref{app:candidates}). \emph{Skipping tasks that failed every reference run} cut cost by 10--13\%, with detection limits and false blocks within a point of the gate's, because such tasks cannot drop much. \emph{Also skipping tasks that always passed} worked badly. Real regressions break such tasks (17.5 points of gpt-5.4-mini's 30-point \ty{cancel} drop), and the \ty{no_action} limit rose from 17--18 to 35--54 points. An \emph{anytime-valid} gate, a betting test \citep{waudbysmith2024} on paired runs whose 5\% false-block bound holds at any stopping time without calibration, blocked the identical agent at most 1\% of the time but needed about 1.8 times the conversations, and its limits were 1--5 points worse.

\subsection{A second agent model}\label{sec:qwen}
Table~\ref{tab:models} repeats the main analyses on Qwen-3-32B with the same code (20-run reference, correction across its 64 cells, gate calibrated on its own reference). The unchanged Qwen agent is slightly noisier, and the shortcut is wrong about as often. Totals again missed hidden regressions (5\% with 10 runs), the gate caught them in the larger types, and detection limits were nearly the same.

\begin{table}[t]
\caption{Main results on the two agent models (same tasks, customer, graders, and code). Shortcut rates are for changes with no detectable effect. Hidden rows give the realized drop and the gate's block rate with $B=10$.}\label{tab:models}
\footnotesize\setlength{\tabcolsep}{4.5pt}\centering
\begin{tabular}{lll}
\toprule
 & gpt-4.1-mini & Qwen-3-32B\\
\midrule
Reference pass rate; spread of 20 unchanged runs & 64.3\%; 11.4 points & 54.6\%; 13.2 points\\
Mean per-task $p(1-p)$; mixed tasks in 10 baseline runs & 0.127; 79 of 114 & 0.137; 82 of 114\\
Shortcut wrong, $\theta=2$ / $\theta=5$ & 58--70\% / 22--37\% & 52--73\% / 18--44\%\\
Gate false blocks, identical agent ($B=10$) & 6\% & 6\%\\
Hidden \ty{multi} / \ty{exchange} regression & $-18.5$: 100\%; $-16.9$: 96\% & $-18.2$: 100\%; $-17.3$: 99\%\\
Hidden \ty{cancel} regression (8 tasks) & $-20.0$: 72\% & $-16.2$: 39\%\\
Detection limit with 10 runs, by type & 13--24 points & 12--24 points\\
Remove ``call once'' (C06) / example conversation (C25) & $+3.5$, help / $+6.4$, help & $-5.4$, hurt / $+1.5$, none\\
\bottomrule
\end{tabular}
\end{table}

Some effects differed between the models. Removing the ``call once'' rule helped gpt-4.1-mini ($+3.5$ [$+0.7$, $+6.1$]) but hurt Qwen-3-32B ($-5.4$ [$-7.6$, $-3.0$], $q=0.02$), and at $\theta=5$ the shortcut missed this regression in 46\% of pairs. Tested directly, the difference between the two models is 8.8 points [$+5.2$, $+12.3$] ($p<0.001$, also after Bonferroni correction for the eight shared changes; Appendix~\ref{app:stats}).

\section{Recommendations for practitioners}
\begin{table}[t]
\caption{Testing recipe: run the unchanged agent 10 times once and reuse these runs; after each run of a change, $z$-test the total and every task type with a calibrated boundary (Appendix~\ref{app:stats}); block as soon as one is clearly worse; ship after 5 runs. Skipping always-failed tasks saves about 10\% (\sect{sec:testbed}). Rates on gpt-4.1-mini (Table~\ref{tab:gate}).}\label{tab:recipe}
\footnotesize\centering
\begin{tabular}{lrr}
\toprule
 & One-run shortcut & Recipe\\
\midrule
Unchanged agent wrongly blocked & 32\% & 6\%\\
Clear regression caught (gpt-5.4-mini, $-12.9$) & 98\% & 100\%, after 1--2 runs\\
Planted hidden drop caught, \ty{multi} / \ty{exchange} ($-18.5$ / $-16.9$) & 33\% & 95\% / 84\%\\
Planted hidden drop caught, 8-task \ty{cancel} ($-20.0$) & 32\% & 53\%\\
Conversations per change & 114 & at most 570\\
\bottomrule
\end{tabular}
\end{table}

Table~\ref{tab:recipe} gives a testing recipe based on these results. If a team will do all its runs regardless, a corrected per-type test at the end catches slightly more (Table~\ref{tab:pertype}). Whichever test is used, the benchmark needs enough tasks in each type that matters, which here meant 20--30 or more. We also recommend testing all types, since none of our 16 type-level predictions could be confirmed, and retesting a change on every agent model in use. Removing the ``call once'' rule (C06) helped gpt-4.1-mini overall ($+3.5$ points) and hurt Qwen-3-32B ($-5.4$; Table~\ref{tab:models}).

\section{Scope and limitations}\label{sec:limitations}
\paragraph{Scope.} The study covers \taub{} 2.0 retail with a gpt-4.1 simulated customer and two agent models from different families, one closed and one open-weight. The main rates held on both (\sect{sec:qwen}). The released code recomputes detection limits for other benchmarks.

\paragraph{Hidden regressions in practice.} No change we ran produced a significant regression confined to one type (the closest, ``be proactive'' (C04) on Qwen-3-32B, dropped \ty{address_or_payment} by 13.1 points with a flat total, $q=0.30$; Appendix~\ref{app:qwen}), so detection of them rests on synthetic worlds and on drops planted into real runs. Those worlds hold the total flat by design, so a totals test is bound to miss them. Type-level effects hidden by a flat total do occur (reordering the policy raised \ty{return}), but we do not know how often real changes produce drops of this kind.

\paragraph{Assumptions.} The gate assumes independent conversations and a normal approximation, both checked (Appendix~\ref{app:stats}). The anytime-valid variant drops the approximation. Users are simulated, as in all such benchmarks. An exploratory audit of 50 failures blamed the agent for 70\% (Appendix~\ref{app:audit}).

\section{Conclusion}
On both agent models we tested, one run before and one run after a change was not a reliable test. At a 2-point threshold it misjudged most do-nothing changes, and comparing totals missed regressions confined to one task type even with 10 runs. Testing every type caught most large regressions of this kind in the larger types. Doing so after each run lets a team stop early on a bad change, at up to five times the cost of one run. Small types remain hard to protect, and we have only tested one domain. The released runs can be used to score other tests without model calls.

\bibliographystyle{abbrvnat}
\bibliography{references}

\clearpage
\appendix
\section{Changes: exact edits}\label{app:changes}
Among the changes we ran, C02, C04, C05, C16, C17, and C25 add text, C06 and C11 remove it, C09 reorganizes it, and C16 and C17 are rephrasings of each other, covering the main kinds of prompt change found by \citet{tafreshipour2025} except formatting, whose two changes (bullet-point replies, C18, and the policy rewritten as bullets, C19) were among those not run. C14, C15, and C24 are model changes and C20 is an engineering change, which that study does not cover. Each change edits only what the agent sees. Exact texts of the 13 changes we ran are below; the full file of 26 changes with predictions, dated 2026-11-26, is in the release. ``Instructions'' is the short agent instruction block in the system prompt; ``policy'' is the retail policy text the agent reads.

\textbf{C02}\enspace Add to instructions: ``Be warm and empathetic. Acknowledge the customer's feelings and thank them for their patience.''

\textbf{C04}\enspace Add to instructions: ``Be proactive: anticipate what else the customer may need and offer to take care of it.''

\textbf{C05}\enspace Add to instructions: ``Your top priority is customer satisfaction. Whenever possible, find a way to accommodate the customer's request.''

\textbf{C06}\enspace Delete from policy: ``Exchange or modify order tools can only be called once per order. Be sure that all items to be changed are collected into a list before making the tool call!!!'' The tool descriptions still say the tools can be called only once.

\textbf{C09}\enspace Move the action sections of the policy (cancel, modify, return, exchange) above the ``Domain basic'' section. The text is unchanged.

\textbf{C11}\enspace Keep only the first sentence of every tool description.

\textbf{C14, C15, C24}\enspace Agent model changed from gpt-4.1-mini-2025-04-14 to gpt-4.1-2025-04-14, gpt-4.1-nano-2025-04-14, and gpt-5.4-mini-2026-03-17 respectively (C24 is a reasoning model, run with default settings and no temperature).

\textbf{C16, C17}\enspace Append the same policy conditions to each action tool's description, framed as ``Call this tool only when\ldots'' (C16) or ``Do NOT call this tool if\ldots'' (C17). For example, for \ty{cancel_pending_order}: C16, ``Call this tool only when the order status is `pending', the reason is `no longer needed' or `ordered by mistake', and the user has explicitly confirmed (yes).''; C17, ``Do NOT call this tool if the order status is not `pending', the reason is anything other than `no longer needed' or `ordered by mistake', or the user has not explicitly confirmed (yes).'' The same pattern is applied to the item, address, and payment modification tools, returns, exchanges, and transfer to a human.

\textbf{C20}\enspace The agent sees only the system prompt and its last 20 messages; the cut starts at the first customer message among them, so no tool result is separated from its call. In one of the 1,140 conversations (task 20, run 3), the last 20 messages contained no customer message, and for one turn the agent saw only the system prompt. That conversation was scored as a fail and can move C20's overall estimate by at most 0.1 points.

\textbf{C25}\enspace Add to instructions one invented example of a correct exchange, about 20 lines long (a customer exchanging a desk lamp for another color). All names, ids, and items are made up; we checked that none of the ids occur in the benchmark database.

The 13 changes not run are: concise replies (C01), plan before acting (C03), removing the ``remind the customer to list all items'' sentences (C07), removing the ``Domain basic'' section (C08), removing the general confirmation paragraph (C10), clarifying the exchange and modify-items tools (C12), temperature 0.7 (C13), bullet-point replies (C18), policy rewritten as bullets (C19), hiding out-of-stock variants (C21), removing the \ty{calculate} tool (C22), adding five unrelated tools (C23), and a ``never deviate from the policy'' line (C26).

\paragraph{Order of selection.} The core set of 13 and all predictions were fixed on 2026-11-26. On 2026-11-27, after C14 and C15 had run, we scheduled C00, C02, C09, C04, C05, and C17 next, chosen by role, and deferred the decision on the remaining six (C16, C24, C06, C11, C20, C25) until that set had finished. All six were then run. The last two, C11 and C25, were run after a first analysis of the other 11 changes. Table~\ref{tab:health} gives the run dates.

\section{Run details}\label{app:runs}
\begin{table}[t]
\caption{Setup.}\label{tab:setup}
\small\centering
\begin{tabular}{ll}
\toprule
Benchmark & \taub{} 2.0 (v2.0.0), retail, 114 tasks\\
Agent & gpt-4.1-mini-2025-04-14, temperature 0\\
Simulated customer & gpt-4.1-2025-04-14, temperature 0\\
Graders & official: gpt-5.4-mini-2026-03-17 (judge), gpt-5.5 (communication)\\
Conditions & baseline, no-change repeat (C00), 13 changes\\
Runs per condition & 10 (each run covers all 114 tasks once)\\
Conversations & 15 conditions $\times$ 1,140 = 17,100, all scored\\
Dates & 2026-11-25 to 2026-11-29\\
Second agent model & Qwen-3-32B, temperature 0, thinking off; 10 conditions, 11,400, all scored\\
 & 2026-11-30 to 2026-12-02\\
\bottomrule
\end{tabular}
\end{table}

All gpt-4.1-mini conditions ran 114 tasks $\times$ 10 runs with 4 conversations in parallel, between 2026-11-25 and 2026-11-29 (Table~\ref{tab:health}). Uninterrupted conditions ran in about 2.6--2.9 hours (C24, a reasoning model, in 3.9 hours). Order: baseline (11-25 and 11-26), C14, C15, C00, C02, C09, C04, C05, C17, C24, C20, C06, C16, C11, C25. When a run was interrupted, the remaining and failed conversations were completed with \taub{}'s resume mode, which skips finished conversations; in each case the resumed run began within 2 hours, except C05, whose 100 rerun conversations ran about 6 hours after the rest. ``Too many errors'' and step-limit endings are agent failures and are scored as fails. C24's agent is the same model as the natural-language judge, which did not prevent it from scoring worse.

\begin{table}[t]
\caption{Run health per condition. ``Resumed'': conversations completed in a resumed run after an interruption. ``Filtered'': requests rejected by the provider's content filter, all of which succeeded on retry.}\label{tab:health}
\scriptsize\centering
\begin{tabular}{llrrll}
\toprule
Condition & Date (PST) & Resumed & Filtered & Agent errors & Cause of interruption\\
\midrule
Baseline & 11-25, 11-26 & 0 & 0 & 0 & ---\\
C14 & 11-26 & 0 & 3 & 0 & ---\\
C15 & 11-26 & 86 & 1 & 28 too many errors, 1 step limit & expired credential\\
C00 & 11-27 & 0 & 1 & 0 & ---\\
C02 & 11-27 & 0 & 0 & 0 & ---\\
C09 & 11-27 & 0 & 1 & 1 too many errors & ---\\
C04 & 11-27 & 0 & 0 & 0 & ---\\
C05 & 11-27, 11-28 & 100 & 0 & 0 & network drop\\
C17 & 11-28 & 0 & 0 & 0 & ---\\
C24 & 11-28 & 19 & 2 & 3 too many errors, 2 step limit & network errors\\
C20 & 11-28 & 95 & 2 & 0 & local process restart\\
C06 & 11-28 & 0 & 0 & 0 & ---\\
C16 & 11-28, 11-29 & 998 & 0 & 0 & expired credential\\
C11 & 11-29 & 0 & 1 & 0 & ---\\
C25 & 11-29 & 0 & 0 & 0 & ---\\
\bottomrule
\end{tabular}
\end{table}

\section{Per-type effects}\label{app:types}
Table~\ref{tab:types} gives every estimated effect (change minus the 20-run reference, in points). Bold cells are significant after Benjamini--Hochberg correction over the 104 cells. Type effects of 10 points or more that are not bold occur in the 8-task types, where noise alone produces differences of that size (the C00 row).

\begin{table}[t]
\caption{Estimated effects per type (points). Reference pass rates in the second row. The C00 row compares C00 with the baseline only (10 vs 10 runs) and is not part of the correction.}\label{tab:types}
\scriptsize\centering
\begin{tabular}{lrrrrrrrr}
\toprule
 & Overall & \ty{multi} & \ty{exchange} & \ty{return} & \ty{modify_items} & \ty{no_action} & \ty{addr/pay} & \ty{cancel}\\
Tasks & 114 & 30 & 24 & 20 & 14 & 10 & 8 & 8\\
Reference (\%) & 64.3 & 54.3 & 62.3 & 66.8 & 52.1 & 95.5 & 73.8 & 75.0\\
\midrule
C02 & $-1.9$ & $-3.7$ & $-0.6$ & $-1.7$ & $+0.7$ & $+0.5$ & $-1.3$ & $-7.5$\\
C04 & $+1.4$ & $+0.0$ & $-1.9$ & $+4.7$ & $+1.4$ & $+1.5$ & $+6.2$ & $+2.5$\\
C05 & $+0.0$ & $-1.0$ & $+0.6$ & $+4.7$ & $-2.9$ & $-0.5$ & $-3.8$ & $+0.0$\\
C06 & $\mathbf{+3.5}$ & $+4.7$ & $+5.2$ & $+3.7$ & $+0.0$ & $+1.5$ & $+11.2$ & $-6.2$\\
C09 & $+1.3$ & $-5.3$ & $+2.3$ & $\mathbf{+9.8}$ & $-7.1$ & $+0.5$ & $+10.0$ & $+8.8$\\
C11 & $+0.7$ & $+3.0$ & $+1.0$ & $+3.2$ & $-7.1$ & $-0.5$ & $+1.2$ & $-1.2$\\
C14 & $\mathbf{+9.5}$ & $\mathbf{+12.0}$ & $\mathbf{+14.0}$ & $\mathbf{+10.3}$ & $\mathbf{+9.3}$ & $-3.5$ & $+11.2$ & $+0.0$\\
C15 & $\mathbf{-37.5}$ & $\mathbf{-48.7}$ & $\mathbf{-33.1}$ & $\mathbf{-29.2}$ & $\mathbf{-36.4}$ & $\mathbf{-26.5}$ & $\mathbf{-36.3}$ & $\mathbf{-46.2}$\\
C16 & $\mathbf{+3.7}$ & $+6.7$ & $-2.3$ & $+6.2$ & $+3.6$ & $-0.5$ & $\mathbf{+13.7}$ & $+0.0$\\
C17 & $+1.5$ & $+5.0$ & $+0.6$ & $+1.8$ & $-4.3$ & $+2.5$ & $+11.2$ & $-10.0$\\
C20 & $+1.1$ & $-0.3$ & $+2.3$ & $+1.8$ & $-0.7$ & $-0.5$ & $+7.5$ & $+0.0$\\
C24 & $\mathbf{-12.9}$ & $\mathbf{-21.3}$ & $-5.2$ & $\mathbf{-12.2}$ & $+5.7$ & $\mathbf{-12.5}$ & $\mathbf{-21.3}$ & $\mathbf{-30.0}$\\
C25 & $\mathbf{+6.4}$ & $\mathbf{+12.3}$ & $+6.0$ & $\mathbf{+10.8}$ & $-5.0$ & $+0.5$ & $+2.5$ & $+5.0$\\
\midrule
C00 vs baseline & $-0.4$ & $-2.7$ & $-4.6$ & $+0.5$ & $+7.1$ & $+5.0$ & $-10.0$ & $+7.5$\\
\bottomrule
\end{tabular}
\end{table}

\begin{figure}[t]
\centering
\includegraphics[width=.95\linewidth]{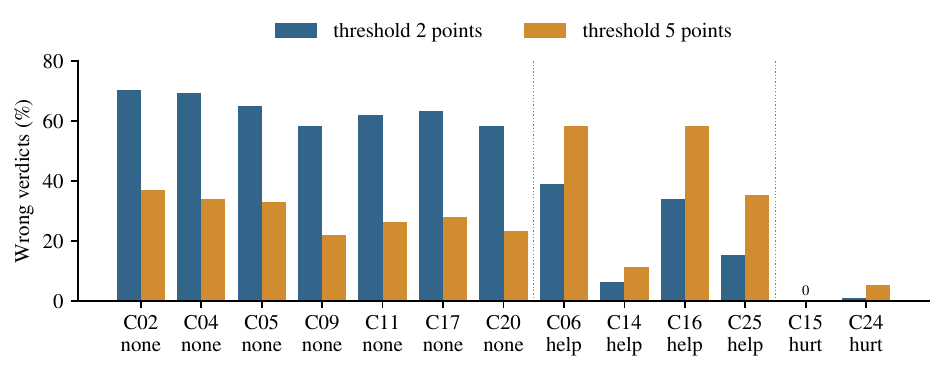}
\caption{Wrong-verdict rate of the single-run shortcut for each change (gpt-4.1-mini), at two thresholds, grouped by the change's estimated effect.}
\label{fig:shortcut}
\end{figure}

\paragraph{Scoring the predictions.} An overall prediction is right if it matches the overall verdict; ``none to small drop'' counts as right when the verdict is none or hurt. A type-level prediction is confirmed if that type's effect is significant after correction and in the predicted direction. The 16 type-level predictions cover 8 changes. Before correction, 5 of the 16 bootstrap intervals exclude zero: three in the predicted direction (C11 on \ty{modify_items}, $-7.1$; C17 on \ty{cancel}, $-10.0$; C25 on \ty{exchange}, $+6.0$) and two opposite (C06 on \ty{exchange}, $+5.2$; C17 on \ty{address_or_payment}, $+11.2$).

\section{Second agent model}\label{app:qwen}
\paragraph{Setup.} The agent is Qwen-3-32B (open weights) behind an OpenAI-compatible endpoint, with \taub{}'s standard agent code, prompt, and tools unchanged (the launcher's \texttt{-{}-agent qwen} option), temperature 0, and thinking mode off through the chat template (\ty{enable_thinking=false}). With thinking on, its reasoning text appeared inside the replies sent to the customer. The customer, graders, tasks, and benchmark version are those of the main study. The two models were not run at the same time: the Qwen conditions ran from 2026-11-30 to 2026-12-02, in the order baseline, C00, C02, C06, C09, C11, C25, C04, C05, C17. The first two baseline runs served as a pilot (pass rate in a usable range, no tool-call format failures) before the rest were started, and are included.

\paragraph{Run health.} Network drops interrupted C00 (4 conversations), C06 (281), C09 (7), C25 (7), and C04 (4); these were rerun through resume mode, so all 11,400 conversations are scored. Qwen's context window is 40,960 tokens; three conversations (C11, task 63, run 5; C25, task 52, run 1; C05, task 76, run 3) exceeded it and were restarted by \taub{}'s retry logic like a network error, which can move those conditions by at most 0.2 points. Agent failures, scored as fails: 24 ``too many errors'' and 5 step-limit endings across the ten conditions.

\paragraph{Per-type effects.} Table~\ref{tab:qwentypes} gives every estimated effect. None of the 56 type cells is significant after correction across the 64 Qwen cells (smallest $q=0.24$); the C00 row shows noise of up to 11 points in the 8-task types. The closest to a hidden regression is C04 on \ty{address_or_payment}: $-13.1$ with a flat total ($p=0.03$ before correction, $q=0.30$), which the gate blocked in 31\% of replays. C06's drop on Qwen-3-32B is not explained by the rule it removes: Qwen repeated an exchange or modify call on the same order in 26.3\% of the conversations that used these tools with the rule and 27.9\% without it (gpt-4.1-mini: 7.0\% and 9.4\%; \ty{repeat_calls.py}), and the drop spans every type, including \ty{return}, which uses neither tool.

\begin{table}[t]
\caption{Qwen-3-32B: estimated effects per type (points), change minus the 20-run Qwen reference. Bold: significant after Benjamini--Hochberg over the 64 cells. The C00 row compares C00 with the baseline only.}\label{tab:qwentypes}
\scriptsize\centering
\begin{tabular}{lrrrrrrrr}
\toprule
 & Overall & \ty{multi} & \ty{exchange} & \ty{return} & \ty{modify_items} & \ty{no_action} & \ty{addr/pay} & \ty{cancel}\\
Reference (\%) & 54.6 & 51.8 & 53.3 & 57.5 & 44.3 & 80.5 & 59.4 & 41.9\\
\midrule
C02 & $-1.2$ & $-4.8$ & $-3.3$ & $-4.5$ & $+3.6$ & $-2.5$ & $+4.4$ & $+14.4$\\
C04 & $-0.2$ & $+1.2$ & $+1.2$ & $-1.5$ & $+4.3$ & $-2.5$ & $-13.1$ & $+1.9$\\
C05 & $+2.0$ & $+0.5$ & $+0.0$ & $+1.0$ & $+7.1$ & $-0.5$ & $-0.6$ & $+13.1$\\
C06 & $\mathbf{-5.4}$ & $-6.5$ & $-7.9$ & $-5.5$ & $-2.9$ & $-2.5$ & $-3.1$ & $-3.1$\\
C09 & $-0.5$ & $-2.2$ & $-3.3$ & $-4.5$ & $+2.1$ & $+1.5$ & $+6.9$ & $+9.4$\\
C11 & $-1.1$ & $+1.5$ & $-2.9$ & $-4.5$ & $+2.9$ & $-0.5$ & $-4.4$ & $-0.6$\\
C17 & $+1.6$ & $-0.8$ & $+1.2$ & $-3.5$ & $+6.4$ & $+2.5$ & $+3.1$ & $+13.1$\\
C25 & $+1.5$ & $+1.2$ & $-3.3$ & $+2.0$ & $-2.9$ & $+6.5$ & $+14.4$ & $+4.4$\\
\midrule
C00 vs baseline & $-0.2$ & $+1.0$ & $+0.8$ & $+3.0$ & $-5.7$ & $-1.0$ & $-11.3$ & $+6.2$\\
\bottomrule
\end{tabular}
\end{table}

\paragraph{Gate and replay.} The boundary calibrated on Qwen's reference is $C=2.91, 2.98, 3.06$ for $B=3,5,10$. The hidden \ty{cancel} drop in Table~\ref{tab:models} was caught less often than on gpt-4.1-mini because Qwen's low pass rates on that type limited it to 16 points, below the type's 24-point limit. In the measured C06 world (overall $-5.4$, just past the 5-point margin), totals with 10 runs blocked 97\% and the gate 78\%, after 5.5 runs on average; the gate spends part of its error budget on the seven types. In replay on the real Qwen runs, the gate falsely blocked C00 in 7\% of draws and the shortcut in 31\%, and planted drops of 20 points in \ty{multi} and 17 in \ty{exchange} were caught in 84--99\% of draws. Full outputs are in \ty{analysis/qwen/} in the release.

\section{Statistical details}\label{app:stats}
\paragraph{Gate statistic.} For task $i$, let $r_i$ be its passes in the $R=10$ reference runs and $c_i$ its passes in the first $k$ change runs, with pooled rate $\bar p_i=(r_i+c_i)/(R+k)$. For a scope $S$ (all tasks, or one type) with $n_S$ tasks, the effect and its standard error are
\[
\hat\Delta_S=\frac{100}{n_S}\sum_{i\in S}\Bigl(\frac{c_i}{k}-\frac{r_i}{R}\Bigr),\qquad
\mathrm{SE}_S=\frac{100}{n_S}\sqrt{\sum_{i\in S}\bar p_i(1-\bar p_i)\Bigl(\frac1R+\frac1k\Bigr)},
\]
and $z_S=\hat\Delta_S/\mathrm{SE}_S$. After each change run $k=1,\dots,B$, the gate blocks if $\min_S z_S<-C$. $C$ is the negative of the 5th percentile of $\min_{k\le B}\min_S z_S$ over 4,000 simulated experiments on the identical-agent world. Calibration with a different random seed (2,000 experiments) gave $C=2.97, 3.04, 3.18$ for $B=3,5,10$, against $2.96, 3.08, 3.13$.

\paragraph{Assumptions.} The gate's $z$-statistics assume independent conversations, which we checked (\sect{sec:estimates}), and a normal approximation, whose false-block rate we calibrated by simulation and confirmed on the real runs. Effects are estimates from 10 runs per change; changes smaller than about 3 points may be classed as null, and the shortcut's error rates depend on that classification and on the threshold.

\paragraph{Using the gate elsewhere.} $C$ depends on the benchmark and must be recalibrated: the released \ty{calibrate} function (\ty{method_sim.py}; worked example in \ty{gate_example.py}) takes a reference's per-task pass rates and any task-type labels and returns $C$ for a budget $B$ in seconds. It draws conversations independently, so where outcomes may be correlated (for example, tasks sharing a customer or database state), the independence check of \sect{sec:estimates} should be repeated first; positively correlated outcomes would make the calibrated gate block too often.

\paragraph{Totals and per-type tests.} Method (ii) uses the same statistic with $S$ = all tasks and $k=N$, one-sided at $z<-1.645$, with no sequential looks. Method (iii) uses it once for each of the seven types at $k=N$, converts each $z_S$ to a one-sided $p$-value, and blocks if Benjamini--Hochberg at 5\% rejects any of them. Table~\ref{tab:pertype} compares both with the gate on the same simulated experiments (\ty{extra_tests.py}, seed 41; gate rates can differ from Table~\ref{tab:gate} by a few points because of the seed).

\begin{table}[t]
\caption{Testing each type once after a fixed number of runs, against totals and the sequential gate: share of 4,000 simulated experiments that block the change. Planted rows give the intended drop in the target type; the total is unchanged. For the gate, the mean number of runs used is in parentheses.}\label{tab:pertype}
\scriptsize\centering
\begin{tabular}{llrrrrr}
\toprule
Model & World & Totals, 10 runs & Types, 5 runs & Types, 10 runs & Gate, 5 & Gate, 10\\
\midrule
gpt-4.1-mini & Identical agent & 0.06 & 0.07 & 0.06 & 0.04 (4.9) & 0.04 (9.7)\\
 & Planted \ty{multi} $-10$ & 0.05 & 0.49 & 0.68 & 0.32 (4.4) & 0.48 (7.6)\\
 & Planted \ty{multi} $-20$ & 0.05 & 0.98 & 1.00 & 0.95 (2.4) & 1.00 (2.7)\\
 & Planted \ty{exchange} $-10$ & 0.05 & 0.43 & 0.59 & 0.28 (4.4) & 0.41 (7.8)\\
 & Planted \ty{exchange} $-20$ & 0.05 & 0.93 & 0.99 & 0.84 (2.9) & 0.95 (3.5)\\
 & Planted \ty{cancel} $-10$ & 0.05 & 0.22 & 0.26 & 0.14 (4.7) & 0.17 (9.0)\\
 & Planted \ty{cancel} $-20$ & 0.06 & 0.69 & 0.85 & 0.52 (3.8) & 0.70 (6.0)\\
\midrule
Qwen-3-32B & Identical agent & 0.05 & 0.06 & 0.06 & 0.05 (4.9) & 0.06 (9.6)\\
 & Planted \ty{multi} $-10$ & 0.05 & 0.46 & 0.65 & 0.33 (4.3) & 0.53 (7.3)\\
 & Planted \ty{multi} $-20$ & 0.05 & 0.98 & 1.00 & 0.95 (2.3) & 1.00 (2.5)\\
 & Planted \ty{exchange} $-10$ & 0.05 & 0.44 & 0.61 & 0.31 (4.4) & 0.48 (7.5)\\
 & Planted \ty{exchange} $-20$ & 0.05 & 0.96 & 1.00 & 0.91 (2.6) & 0.99 (2.9)\\
 & Planted \ty{cancel} $-10$ & 0.05 & 0.12 & 0.17 & 0.09 (4.8) & 0.12 (9.3)\\
 & Planted \ty{cancel} $-20$ & 0.06 & 0.37 & 0.56 & 0.23 (4.6) & 0.40 (8.1)\\
\bottomrule
\end{tabular}
\end{table}

\paragraph{Comparing C06 across models.} The difference is C06's effect on gpt-4.1-mini minus its effect on Qwen-3-32B. Its 95\% interval comes from a bootstrap that resamples runs within each condition and model (20,000 draws). Its $p$-value comes from 10,000 permutations that shuffle each task's 30 outcomes between reference and change within each model.

\paragraph{Shortcut rates.} The 200 pairs per change reuse the same 30 runs, so they are not independent observations. The rates are empirical pairwise rates for this dataset, and their 95\% intervals come from resampling runs.

\paragraph{Effect estimates and intervals.} Effects are differences of mean pass rates over runs. Bootstrap intervals resample, within each condition, its runs with replacement (2,000 draws) and take the 2.5th and 97.5th percentiles. Permutation $p$-values use 10,000 shuffles of each task's 30 outcomes between reference and change.

\paragraph{Detection limits.} For Table~\ref{tab:limits}, we plant drops of $5,6,7,\dots$ points in one type as in \sect{sec:gate}, run 2,000 experiments at each size, and report the realized drop of the first size at which the block rate reaches 80\%. The Monte Carlo standard error of each power estimate near 80\% is about 0.9 percentage points, so a limit can move by about one point between seeds. The limits are for this benchmark's per-task pass rates; types whose tasks pass close to 50\% of the time are noisier and would need larger drops.

\section{Replay on the real runs}\label{app:replay}
To check that the simulation is not an artifact of its assumptions, we replay the methods on the saved runs: the 10 real baseline runs are the reference, and each of 2,000 draws takes 5 of a condition's 10 real runs in random order for the gate (5-run budget) and one random real pair for the shortcut. On C00, the gate falsely blocks 7\% of draws (simulation: 6\%) and the shortcut 32\% (simulation: 32\%). Real regressions C15 and C24 are blocked in every draw. We also plant hidden regressions into C00's real runs by flipping passes to fails in one type and the same number of fails to passes elsewhere, keeping each run's total unchanged. The gate catches planted drops of 19 points in \ty{multi} and 23 in \ty{exchange} in 99--100\% of draws, while the shortcut stays at 32--35\%. Planted \ty{cancel} drops are caught less often than in simulation, because C00 happened to run 7.5 points above the baseline on \ty{cancel}, which offsets the planted drop. The opposite holds for \ty{exchange} and \ty{multi}. A replay has only one reference sample and inherits its noise, which is why the simulation, which averages over many reference samples, is our main result.

\paragraph{False blocks and run order.} Over all 30,240 ordered choices of 5 of C00's 10 runs, the gate falsely blocks 6.5\%, at run 3 on average. The order in which the runs were actually made is one of these: the gate blocks it after run 3, on \ty{address_or_payment}, one of the two 8-task types. A calibrated gate will do this for about one harmless change in twenty, so a block on a small type should be followed by a closer look.

\section{Robustness of the gate}\label{app:robust}
The boundary is calibrated on one null world, the reference rates. On five other null worlds, using the per-task rates of C14, C24, or C15, rates pulled halfway toward 0.5, or the reference rates shuffled across types, the gate's false-block rate stayed between 2.6\% and 5.6\% for every budget, so calibrating on the reference was conservative. We also built hidden 20-point regressions in two other ways (\ty{review_checks.py}, part E): (a) removing the passes of the most reliable tasks in the target type instead of lowering every task, with the lost passes added back across all other types; and (b) the same concentrated drop, with the lost passes added back only in \ty{return}. With 10 runs the gate blocked these 99--100\% of the time for \ty{multi} and \ty{exchange} and 61\% for \ty{cancel} (69\% under the main construction in the same simulation, 72\% in Table~\ref{tab:gate}). Like the main construction, these are planted regressions (\sect{sec:limitations}).

\paragraph{Blocks in gain worlds.} Some gate blocks in ``gain'' worlds are real small drops inside a better total, for example C14 on \ty{no_action} (effect in that world $-3.5$) and C06 on \ty{cancel} ($-6.2$); whether these count as errors depends on the margin a team chooses.

\section{Candidate improvements scored on the testbed}\label{app:candidates}
We scored three variants of the gate on both models with the saved runs only (\ty{stronger_gate.py}, seed 31; simulation numbers can differ from Table~\ref{tab:gate} by a few points because of the seed). \emph{Skip-fail} drops tasks that failed all 10 reference runs; \emph{subset} also drops tasks that passed all 10. Both are chosen from each experiment's own reference runs (on average 103 and 74 of 114 tasks kept for gpt-4.1-mini, 99 and 77 for Qwen-3-32B), use the gate statistic over the kept tasks, and have their own calibrated boundary. The subset is scored at equal conversation cost: 15 runs (14 for Qwen) instead of 10.

\begin{table}[t]
\caption{Candidate gates, 10-run budget (subset: equal cost). False blocks: identical-agent simulation, and replay of the real C00 runs (budget 5; subset 7; anytime-valid 10). Hidden: block rate for planted 20-point drops in \ty{multi} / \ty{exchange} / \ty{cancel}. Limits: smallest drop caught with 80\% probability, in the four larger types / the two 8-task types / \ty{no_action}.}\label{tab:candidates}
\scriptsize\centering
\begin{tabular}{llrrrll}
\toprule
Model & Gate & False blocks & Replay C00 & Conversations & Hidden & Limits (points)\\
\midrule
gpt-4.1-mini & per-type gate & 4\% & 7\% & 1,106 & 1.00 / 0.96 / 0.68 & 13--16 / 23--24 / 17\\
 & skip-fail & 5\% & 3\% & 992 & 1.00 / 0.96 / 0.69 & 12--16 / 23--24 / 16\\
 & subset & 5\% & 14\% & 1,102 & 1.00 / 0.94 / 0.26 & 11--19 / 33--35 / 54\\
 & anytime-valid & 1\% & 0\% & 1,136 & 0.99 / 0.90 / 0.49 & 15--19 / 27--28 / 20\\
\midrule
Qwen-3-32B & per-type gate & 5\% & 6\% & 1,101 & 1.00 / 0.98 / 0.36 & 13--15 / 22--24 / 18\\
 & skip-fail & 6\% & 4\% & 954 & 1.00 / 0.98 / 0.36 & 13--15 / 23--24 / 18\\
 & subset & 5\% & 9\% & 1,041 & 0.99 / 0.97 / 0.51 & 13--17 / 22--26 / 35\\
 & anytime-valid & 0\% & 0\% & 1,138 & 0.98 / 0.94 / 0.18 & 15--17 / 27 / 22\\
\bottomrule
\end{tabular}
\end{table}

\paragraph{Anytime-valid gate.} Change run $j$ is paired with reference run $j$, and for task $i$ let $D_{ij}=c_{ij}-r_{ij}\in\{-1,0,1\}$. For each scope $S$, after $k$ runs,
\[
W_{S,k}=\frac{1}{|\Lambda|}\sum_{\lambda\in\Lambda}\prod_{j\le k}\prod_{i\in S}(1-\lambda D_{ij}),\qquad \Lambda=\{0.05,0.1,0.2,\dots,0.7\},
\]
and the gate blocks when $\max_S W_{S,k}\ge 8/0.05=160$ (eight scopes). If a change lowers no task's pass probability, each factor has expectation at most 1, so $W_{S,k}$ is a nonnegative supermartingale and, by Ville's inequality and a union bound over scopes, the chance of ever blocking is at most 5\%, for any number of runs and any stopping rule. Pairing uses each reference run once, so 10 reference runs allow up to 10 change runs.

\paragraph{Why the subset fails.} Real regressions remove passes from tasks that never failed: of C15's and C24's significant type effects, 3.3--26.2 points lay on tasks that passed or failed every baseline run, almost all on always-passed tasks (C24 \ty{cancel}: 17.5 of 30.0). Always-failed tasks carried at most 0.2 points of any measured drop. Where a type's tasks are mostly mixed, the extra runs help (Qwen \ty{cancel}); where many always pass, the subset misses drops (\ty{no_action}). On the real runs the subset's boundary also did not transfer, falsely blocking C00 in 9--14\% of draws.

\paragraph{Cost of the guarantee.} The anytime-valid gate's error bound needs no simulation model, but it does not average over the reference runs and it corrects for looking at every run and scope. With a 5-run budget it caught the 20-point \ty{multi} drop in 66--70\% of experiments, against 96\% for the calibrated gate; with 10 runs it needed about 1.8 times the conversations to block the \ty{multi} and \ty{exchange} drops.

\section{Fault audit}\label{app:audit}
To understand what the noise consists of, we audited 50 baseline failures drawn uniformly at random from 404. Each was labeled with one primary cause using a fixed rubric: the agent; the simulated customer (it departed from its role card); the task (even a perfect agent and customer could not pass); or the grader. An AI labeler made the first pass on all 50 pages under one rubric (five parallel runs); the author spot-checked four pages. A second, blind AI pass on ten other pages, without access to the stored labels, agreed on the primary cause for 9 of 10; the tenth went to human review. The author then reviewed 24 pages, including every page labeled as a customer fault, changing 5 primary labels, all from customer to agent.

The agent was the primary cause in 35 failures (70\%), the simulated customer in 13 (26\%), and the task or the grader in 2 (4\%). Typical agent errors were miscounting or inventing facts (9 of the 50 failures come from three related tasks that ask for the number of available T-shirt options), picking the wrong variant from long product lists, and breaking policy. Typical customer errors were dropping a goal from the role card after friction and inventing details it was never given. Customer errors add noise to every condition but not bias between conditions, since every condition uses the same customer model and settings; C00 measures that noise directly.

The audit also turned up a known \taub{} bug that is still present in v2.0.0: when \texttt{modify\_\allowbreak{}pending\_\allowbreak{}order\_\allowbreak{}items} changes several items in one call, every changed item is stored with the last new item's price and options \citep{gao2026}. It was reported upstream as issue \#318, and a fix, PR \#322, was closed unmerged. We hit it independently and reported it as issue \#807. The amount charged is correct and grading is not affected, but the order details the agent sees afterwards are wrong. One failed task in our sample matches upstream issue \#714, and two failures (exchanging an item for the same item) match issue \#660.

\paragraph{Scope of the audit.} The audit is exploratory, with one primary label per failure on a sample of 50. The labels come from an AI labeler, with human review of 24 of 50 pages, including every page first labeled a customer fault. The reviewer worked from short AI-written summaries rather than full transcripts, and the AI suggested a label on seven of those pages, so the review is not fully independent, and 24 agent labels were not reviewed by a human. The audit describes failures and does not affect any other result.

\section{Released data and reproducibility}\label{app:release}
\paragraph{What is released.} All 28,500 graded conversations (17,100 with gpt-4.1-mini and 11,400 with Qwen-3-32B) as \taub{} result files, one JSON file per run of 114 tasks; per-task pass/fail results for all 25 run conditions; the task-type labels and the script that assigns them; the file of 26 changes with predictions recorded before running; the launcher that applies each change to \taub{}'s standard agent without modifying \taub{}; and the scripts that produce the results tables and figures (effects and tests, shortcut rates, simulation, replay, robustness, detection limits, prediction scoring, and the second-model analyses).

\begin{sloppypar}\paragraph{Where to obtain.} Code and per-task results: \url{https://github.com/tanukansalgit/tau2-change-eval}. Full conversations: \url{https://doi.org/10.5281/zenodo.25724290}. Clone the code repository as \ty{research/} under \taub{} v2.0.0 (commit \ty{989d3285}) and run \ty{reproduce.sh} to regenerate the results without model calls.\end{sloppypar}

\paragraph{Contents and collection.} Customers, orders, and products are \taub{}'s synthetic retail data; the customer side of every conversation is written by a simulated customer model. The release contains no data about real people. Conversations were produced between 2026-11-25 and 2026-12-02 through hosted model APIs, with the model versions listed in Appendix~\ref{app:runs}. In the released conversations, raw model-provider metadata was removed; messages, tool calls, token counts, and grades are unchanged.

\paragraph{Reproducing.} The results tables and figures can be regenerated from the per-task CSV files without any model calls; the repeated-call rates in Appendix~\ref{app:qwen} need the full conversations. Rerunning conversations requires API access to the same models and \taub{} v2.0.0; because hosted models can change, new runs should first repeat the no-change condition and compare it with our baseline, as C00 did.

\paragraph{Use of AI tools.} AI assistants helped implement the analysis scripts and edit the text, and an AI labeler made the first pass of the fault audit (Appendix~\ref{app:audit}). The author checked all analyses and results.

\paragraph{Intended use and limits.} The data is meant for evaluating methods that decide whether an agent change helped or hurt, on a common set of runs with estimated effects. It describes one benchmark domain, two agent models, and one simulated customer, and should not be used to rank models in general.

\end{document}